\documentclass[conference]{IEEEtran}
\usepackage{times}

\usepackage[numbers]{natbib}
\usepackage{multicol}
\usepackage[bookmarks=true]{hyperref}

\usepackage{amsmath}
\usepackage{amssymb}
\usepackage{booktabs}
\usepackage{graphicx}
\usepackage[table]{xcolor}
\usepackage{pifont}
\usepackage{bm}
\graphicspath{{figures/}}

\hypersetup{
  pdftitle={Contact as a Unified World-Model Interface for Humanoid Whole-Body Interaction},
  pdfauthor={Yifei Yang, Yueyue Hou, Cheng Xu, Zhexin Zhang, Zhixin Wu, Yangyang Xu, Jiannan Li, Shengfeng He}
}
\newcommand{\ours}{ContactWM}

\begin{document}

\title{Contact as a Unified World-Model Interface for Humanoid Whole-Body Interaction}

\author{%
\IEEEauthorblockN{Yifei Yang\textsuperscript{1},
Yueyue Hou\textsuperscript{1},
Cheng Xu\textsuperscript{1},
Zhexin Zhang\textsuperscript{2,3},
Zhixin Wu\textsuperscript{2},
Yangyang Xu\textsuperscript{2},
Jiannan Li\textsuperscript{1},
Shengfeng He\textsuperscript{1}}
\IEEEauthorblockA{\textsuperscript{1}Singapore Management University \quad
\textsuperscript{2}Harbin Institute of Technology, Shenzhen \quad
\textsuperscript{3}Hangzhou Dianzi University}%
}

\maketitle

\begin{abstract}
World models offer an efficient path to humanoid motion tracking compared to costly model-free reinforcement learning.
However, existing humanoid world models observe only the robot state, or add local ground height and clearance, which describe static terrain but not movable objects.
We introduce \ours{}, a world model that represents the environment through pairwise \emph{contact tokens}.
Our key insight is that diverse interactions share the same physical mechanism of local body-surface contact, enabling a uniform token representation across scenes and objects.
At each imagined state, a differentiable geometry query finds the nearest body-surface pairs among robot links, objects, and the scene, and encodes each pair as a token, including surfaces that are close but not yet touched.
The world model can therefore anticipate contact before impact, predict robot and object states from the same tokens, and pass policy gradients through the approaching geometry.
We hypothesize that contact tokens serve as a unified world-model interface across terrain, static scenes, and movable objects, while achieving substantially higher training efficiency than model-free reinforcement learning.
We train one policy per dataset from scratch, using 2{,}031 OmniRetarget clips, 3{,}185 GRAIL clips, and 201 multi-object clips adapted from OmniRetarget.
On OmniRetarget platform climbing, tracking success reaches 56.0\% with contact tokens, compared with 38.6\% with foot and pelvis clearance, 18.4\% with a height grid, and 3.5\% with geometry omitted from the world-model input.
Across the full OmniRetarget training set, \ours{} achieves 80.3\% success versus 26.4\% for PPO at equal simulator steps.

\end{abstract}

\IEEEpeerreviewmaketitle

\suppressfloats[t]
\begin{figure}[t]
  \centering
  \includegraphics[width=\columnwidth]{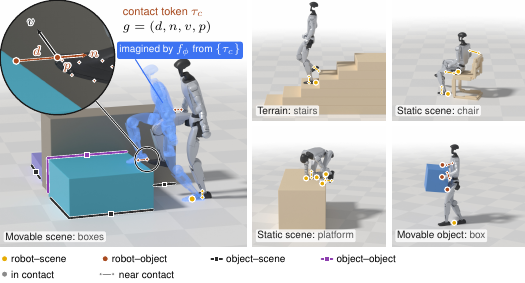}
  \caption{\textbf{Contact tokens as a unified world-model interface.} Each mark shows an active or approaching contact pair, colored by contact type, and the zoom-in lens illustrates the local geometry encoded in a contact token. Using this single interface, \ours{} trains one policy per dataset from scratch in a few hours on one GPU across terrain, static scenes, and movable objects.}
  \label{fig:teaser}
\end{figure}

\begin{figure*}[t]
  \centering
  \includegraphics[width=\textwidth]{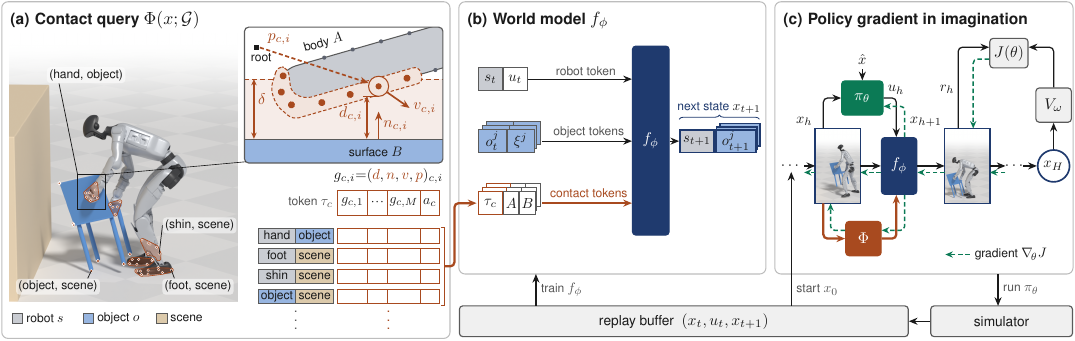}
  \caption{\textbf{Overview of \ours{}.}
  (a)~Contact query: given the robot and object state $x = (s, o)$ and environment geometry $\mathcal{G}$, the differentiable query $\Phi$ encodes each pair of a body $A$ (robot link or object) and a surface $B$ (scene or object) into a contact token $\tau_c$. Orange dots mark the $M$ keypoints of $A$ closest to $B$, $\delta$ is the near-contact band width, and $a_c$ flags active pairs.
  (b)~World model: $f_\phi$ reads a robot token with joint targets $u_t$, one token per object with its description $\xi^j$, and one contact token per active pair carrying the identities of $A$ and $B$ to predict the next state. We instantiate $f_\phi$ as either a Transformer or a fixed-slot MLP (Section~\ref{sec:method}); the no-geometry baseline omits the orange contact tokens.
  (c)~Policy learning: policy gradients (dashed) flow through both $f_\phi$ and $\Phi$ during imagined rollouts, with navy outlines marking imagined states.}
  \label{fig:overview}
\end{figure*}

\section{Introduction}
\label{sec:introduction}

Learning whole-body interaction skills from human demonstrations offers a scalable path towards general-purpose humanoid control, spanning terrain traversal, sitting, and object manipulation.
Recent retargeting pipelines supply thousands of reference motions together with their objects and scenes~\citep{omniretarget,grail}, and existing trackers follow them with a policy that observes a height map for terrain and seats~\citep{grail,videomimic} or an object pose for manipulation~\citep{grail,hdmi,resmimic}, one description per interaction family.
Unifying diverse interactions into a single policy remains costly, typically requiring pretrained controllers, multi-stage distillation, or large PPO budgets~\citep{grail,resmimic,intermimic,videomimic,weave,schulman2017ppo}.

Training policies with first-order gradients through a learned world model offers a compelling alternative, reducing flat-ground motion tracking to hours or less on a single GPU~\citep{supermimic,blinkmimic}.
However, existing humanoid world models observe only the robot state, or add local ground height and clearance for static terrain~\citep{tgi,xsoma,dynamimic}.
Given only the robot state, a world model cannot tell whether a platform blocks the swing foot, and it fails on nearly every platform climb (Table~\ref{tab:main}); an independent study also finds the flat-ground recipe short on object interaction~\citep{virgo}.
Conversely, height maps and ground-clearance features assume a static ground surface and offer little help once objects or scenes can move (Table~\ref{tab:main}).
Yet real-world tasks often involve both at once, such as carrying a box up stairs or moving furniture across uneven terrain.

Our key insight is that terrain, static scenes, and movable objects all act on the robot through the same mechanism: local contact.
Whether the robot climbs a stair, sits on a seat, carries a box, or steps onto a box that rests on another, forces from the environment arise where a body meets a surface.
Representing the environment through these local contacts lets the world model take the same input across every task and predict the next state of both the robot and any movable objects.

We realise this idea in \ours{} (Fig.~\ref{fig:teaser}), using contact as a unified interface between the environment and the world model.
At each imagined state, a differentiable query over the known simulation geometry encodes the closest pairs of a robot link or movable object with a nearby surface as uniform \emph{contact tokens} containing their local geometry.
Pairs are encoded before impact, and policy gradients flow through both the world model and the geometry query, so both respond to an approaching surface.
Two world-model architectures read these tokens: a fast MLP over a fixed set of pairs, and a set-based Transformer for scenes where multiple objects interact.
The tokens serve solely as input to the world model; the policy observes the robot state, the reference, and the object states without querying the geometry.
This cleanly separates physics from task: the world model, given neither the reference nor the reward, learns contact dynamics shared across skills, while the policy focuses purely on tracking the reference.

Our central hypothesis is that contact pairs provide a unified world-model interface across terrain, static scenes, and movable objects.
If it holds, a new kind of interaction brings its demonstrations and its geometry, and no new model input.
We break this hypothesis into three testable sub-hypotheses in Section~\ref{sec:design} and evaluate it by training one whole-body tracking policy per dataset from scratch, jointly on all its skills and in a few hours on one GPU, on 5{,}417 training and 908 test clips from OmniRetarget, GRAIL, and a movable-scene task.
Contact tokens achieve the highest success rate in every setting (Table~\ref{tab:main}), whereas terrain descriptions come close only on the static scenes of GRAIL.
At equal simulator steps, our method outperforms PPO by 54 percentage points on OmniRetarget and reaches 90\% success on GRAIL in less than one tenth of its steps.

\section{Related Work}
\label{sec:related}
\providecommand{\yes}{\textcolor[rgb]{0.13,0.55,0.13}{\ding{51}}}
\providecommand{\no}{\textcolor[rgb]{0.80,0.15,0.15}{\ding{55}}}
\providecommand{\partly}{\textcolor[rgb]{0.90,0.55,0.00}{$\bm{\sim}$}}
\providecommand{\hs}[1]{{\footnotesize #1}}
\begin{table}[t]
  \centering
  \caption{Prior humanoid interaction methods (\partly: partial). \emph{One policy}: a single policy learns all skills of a dataset.}
  \label{tab:prior}
  \setlength{\tabcolsep}{2.3pt}
  \begin{tabular}{lccccccc}
    \toprule
    & & \multicolumn{2}{c}{\hs{Static scene}} & \multicolumn{2}{c}{\hs{Movable objects}} & & \\
    \cmidrule(lr){3-4}\cmidrule(lr){5-6}
    \hs{Method} & \hs{Terrain} & \hs{Sit} & \hs{Climb} & \hs{Single} & \hs{Multi} & \raisebox{0.3ex}[0pt]{\shortstack{\hs{One}\\[-2pt]\hs{policy}}} & \raisebox{0.3ex}[0pt]{\shortstack{\hs{From}\\[-2pt]\hs{scratch}}} \\
    \midrule
    \multicolumn{8}{l}{\emph{Model-free RL}} \\
    OmniRetarget~\citep{omniretarget} & \partly & \no  & \yes & \yes & \no & \no     & \yes \\
    GRAIL~\citep{grail}               & \yes    & \yes & \no  & \yes & \no & \partly & \no  \\
    VideoMimic~\citep{videomimic}     & \yes    & \yes & \no  & \no  & \no & \yes    & \no  \\
    ResMimic~\citep{resmimic}         & \no     & \yes & \no  & \yes & \no & \no     & \no  \\
    \midrule
    \multicolumn{8}{l}{\emph{Model-based RL with a learned world model}} \\
    SuperMimic~\citep{supermimic}     & \no     & \no & \no     & \no & \no & \yes & \yes \\
    XSoma~\citep{xsoma}               & \partly & \no & \no     & \no & \no & \yes & \yes \\
    TGI~\citep{tgi}                   & \yes    & \no & \partly & \no & \no & \yes & \yes \\
    DynaMimic~\citep{dynamimic}       & \yes    & \no & \yes    & \no & \no & \yes & \yes \\
    \midrule
    \textbf{\ours{} (ours)}           & \yes & \yes & \yes & \yes & \yes & \yes & \yes \\
    \bottomrule
  \end{tabular}
\end{table}

\subsection{Interaction Tracking}
Motion tracking with model-free reinforcement learning (RL)~\citep{peng2018deepmimic} now transfers to real humanoids~\citep{beyondmimic}, and recent work extends it to objects and scenes with interaction-preserving references~\citep{omniretarget,grail} and with object-aware rewards or residual policies~\citep{intermimic,hdmi,resmimic}.
The scene usually reaches the policy as a height map~\citep{grail,videomimic}, which describes terrain and seats but not side faces, overhangs, or moving objects, and unifying skills often relies on pretrained controllers or multi-stage distillation (Table~\ref{tab:prior}).

\subsection{World Models for Policy Learning}
Differentiable simulators allow policy gradients by back-propagation through time~\citep{shac}, but contact makes these gradients biased and high in variance~\citep{suh2022}.
A learned world model gives smooth gradients without a differentiable simulator~\citep{pwm,dmo}, and SuperMimic~\citep{supermimic} scales this idea to whole-body tracking on flat ground, where the model receives no geometry, as in our baseline without contact geometry.
On static terrain, concurrent work gives the model the foot clearance~\citep{tgi,xsoma}, the clearance and normal at a quadruped's legs and base~\citep{tgi}, or a local height map~\citep{dynamimic}, each limited to static geometry.
We describe the contact pair instead, whichever body and surface form it, so one interface also covers movable objects (Table~\ref{tab:prior}).
In learned dynamics, contact geometry is supplied to learned simulators~\citep{nerd}; we feed it to the world model so that policy gradients reflect contact.

\section{Problem Formulation}
\label{sec:problem}
\label{sec:problem-tracking}
\label{sec:problem-geometry}

We consider a humanoid that must reproduce a reference motion in which the body is in contact with a movable object or with the scene.
The state $x_t = (s_t, o_t)$ holds the robot state $s_t$ and the poses and twists $o_t = \{o_t^j\}_{j=1}^N$ of all movable objects.
A reference clip $\hat{x}_{0:T}$ is retargeted from human motion, and we mark offline the frames in which each of $L$ robot links is in contact, with its contact point and normal.

A single policy $\pi_\theta$ serves all clips at 50\,Hz and outputs a residual on the reference joint angles, which gives the joint PD targets $u_t$.
Both the policy and the critic observe the robot state, the next reference frame, the pose, twist and description of every movable object, and a contact hint per link with the contact point and normal of the reference.
The reward is a sum of tracking terms, contact terms and regularisers, analytic and differentiable in the state and in the clearance of each link (Eq.~\eqref{eq:clearance}).
An episode terminates when the torso, a wrist, an ankle or an object deviates from the reference by more than a threshold, and a rollout is a \emph{success} when it runs from the first frame of a clip to the last without termination.

We assume that the geometry $\mathcal{G}$ of the scene and of the objects is known during training, as primitives with closed-form signed distance functions (a ground plane, oriented boxes and capsules).
The policy never queries $\mathcal{G}$, receiving only the reference contact hints.

\section{World Model with a Contact Interface}
\label{sec:method}

\subsection{Contact Query and Contact Tokens}
\label{sec:method-query}\label{sec:method-features}
The interface is a contact query $\Phi$ (Fig.~\ref{fig:overview}a) defined on pairs.
A \emph{contact pair} $c = (A, B)$ consists of a body $A$ and a surface $B$ that it may touch.
$A$ is a robot link or a movable object and $B$ is the static scene or a movable object, giving four pair types with ordered object-object pairs.
Pairs that share a body form a \emph{contact chain}, through which the robot acts on bodies it does not touch.
With $L$ robot links and $N$ movable objects, the set $\mathcal{C}$ of candidate pairs has $L(1{+}N) + N^2$ members.
Each body carries keypoints $y_{A,i}$ with radii $\rho_{A,i}$ fixed in its own frame, sampled on the collision geometry of a link and placed at the corners and end points of the primitives of an object.
Forward kinematics places them in the world, and the signed distance function $\phi_B$ of the surface gives the clearance
\begin{equation}
  d_{c,i}(x) = \phi_B\big(y_{A,i}(x)\big) - \rho_{A,i}.
  \label{eq:clearance}
\end{equation}
The distance of a pair is $d_c = \min_i d_{c,i}$.

A token should exist prior to contact, so that the model sees an approaching surface and the policy gradient passes through $\Phi$ before impact.
A pair is therefore \emph{active} when its body is within a distance $\delta$ of the surface, the \emph{near-contact band}, and the pair is among the $K$ pairs of smallest $d_c$.
The selection carries no gradient, and the tokens are differentiable.

For an active pair we keep the $M$ keypoints of smallest clearance and describe each by a 10-D feature vector: its clearance, the surface normal $n = \nabla\phi_B$, its velocity relative to the surface, and its position relative to the robot root.
Vectors are in the heading frame of the robot, so the features do not depend on where it stands or faces, and the \emph{contact token} of the pair is
\begin{equation}
  \tau_c = (g_{c,1}, \dots, g_{c,M}, a_c), \quad g_{c,i} = (d_{c,i}, n_{c,i}, v_{c,i}, p_{c,i}),
  \label{eq:token}
\end{equation}
where the flag $a_c$ marks an active pair and the token of an inactive pair is zero, and the query returns $\Phi(x; \mathcal{G}) = \{\tau_c\}_{c \in \mathcal{C}}$.
Every token is defined the same way, for a foot on a stair as for a box on the floor, so all tokens share one normaliser.
A token holds geometry only, with no identity of its bodies and no force, friction coefficient or mass.

\subsection{Contact-Token World Models}
\label{sec:method-dynamics}
The world model predicts the next state of the robot and the objects as a residual,
\begin{equation}
  x_{t+1} = x_t \oplus \Lambda\, f_\phi\big(\psi(x_t),\; u_t - q_t,\; \xi,\; \Phi(x_t; \mathcal{G})\big),
  \label{eq:wm}
\end{equation}
where $\psi$ expresses the robot and object states in the heading frame, $u_t - q_t$ is the PD target relative to the joint positions, $\Lambda$ is a fixed output scale and $\oplus$ composes the increment with the state.
The description $\xi^j$ of object $j$ holds its category, the half extents of its bounding box and the logarithm of its mass, or the object type alone in the MLP rows of Table~\ref{tab:main} on OmniRetarget.
Friction is not an input, and the static scene enters through the interface alone.
The model is fitted to simulator transitions by regression of the next state over short rollouts on its own predictions; it predicts no contact forces.

We use two architectures for $f_\phi$ (Fig.~\ref{fig:overview}b).
The \emph{MLP} reads all inputs as one vector in which every candidate pair has a fixed slot for its token.
The \emph{Transformer} reads a robot token, one object token per object with its state and $\xi^j$, and one contact token per active pair.
A contact token encodes $\tau_c$ together with the identity of $A$ and $B$, namely learned embeddings of the pair type and of the link, and the state and description of the object when $A$ or $B$ is a movable object.
In every attention layer the robot and object tokens attend to each other and to the contact tokens, which serve only as keys and values, and each then gives the increment of its own state.
No parameter depends on the number of objects or pairs, so one more object adds tokens and leaves the model unchanged.
We use the MLP when the set of pairs is fixed and the Transformer when the number of objects varies, and report both in Table~\ref{tab:main}.

\subsection{Policy Learning through Imagined Rollouts}
\label{sec:method-policy}
Training alternates between collecting transitions with the current policy in parallel simulated environments, fitting the world model to them and updating the policy in imagination.
For a policy update we draw start states from the collected data and roll the policy out in the world model for $H$ steps, recomputing $\Phi$ at every imagined state.
Half of the start states are weighted towards reference frames at which rollouts currently fail or a contact is about to change.
The policy maximises the discounted reward of the imagined steps plus the terminal value predicted by a TD($\lambda$) critic trained on the same rollouts.
The gradient is back-propagated through the reward, the world model and the contact query.

\section{Hypotheses and Evaluation Design}
\label{sec:design}
\label{sec:design-hypotheses}
\label{sec:design-tasks}
\begin{table*}[t]
  \centering
  \caption{Success rate (\%) when one policy learns all categories of a dataset at 0.7 billion steps (0.39 billion on GRAIL), mean of three seeds. Best per column in bold, second best underlined; italic columns split OmniRetarget training clips by category.}
  \label{tab:main}
  \setlength{\tabcolsep}{3.4pt}
  \begin{tabular}{llcccccccccccc}
    \toprule
    & & \multicolumn{6}{c}{OmniRetarget} & & \multicolumn{2}{c}{GRAIL} & & \multicolumn{2}{c}{Movable scene} \\
    \cmidrule{3-8} \cmidrule{10-11} \cmidrule{13-14}
    Method & World-model input & Train & \textit{Box} & \textit{Push chair} & \textit{Climb chair} & \textit{Platform} & Test & & Train & Test & & Train & Test \\
    \midrule
    PPO & -- & 26.4 & 29.3 & 2.7 & 0.0 & 0.5 & 0.0 & & 85.1 & 83.7 & & 39.0 & 21.6 \\
    \midrule
    MLP world model & none & 71.2 & 77.4 & 72.4 & 10.3 & 3.5 & 1.9 & & 82.6 & 83.0 & & 19.4 & 15.2 \\
    & height grid & 71.5 & 77.2 & 70.1 & 7.7 & 18.4 & 5.0 & & 97.9 & 95.0 & & 17.5 & 16.5 \\
    & foot and pelvis clearance & 73.9 & 78.5 & 71.5 & 11.8 & 38.6 & 13.0 & & 98.2 & 95.1 & & 28.5 & 22.8 \\
    \rowcolor{gray!10}
    & contact tokens (ours) & \textbf{80.3} & \textbf{83.1} & \underline{87.4} & \underline{43.3} & \underline{56.0} & \underline{29.0} & & \textbf{99.3} & \underline{96.4} & & \underline{54.0} & \underline{30.6} \\
    \midrule
    Transformer world model & none & 75.6 & 81.5 & 84.6 & 22.4 & 6.3 & 3.7 & & 82.7 & 83.3 & & 28.1 & 28.8 \\
    \rowcolor{gray!10}
    & contact tokens (ours) & \underline{80.2} & \underline{82.1} & \textbf{90.6} & \textbf{56.7} & \textbf{59.8} & \textbf{35.4} & & \underline{99.2} & \textbf{96.7} & & \textbf{73.7} & \textbf{35.9} \\
    \bottomrule
  \end{tabular}
\end{table*}

\subsection{Hypotheses}

H1 (unified interface).
\emph{Contact tokens provide a unified world-model interface across terrain, static scenes and movable objects.}

H2 (training efficiency).
\emph{Learning through a world model with differentiable contact tokens trains whole-body interaction policies more efficiently than model-free RL.}

H3 (sim-to-real transfer).
\emph{A policy trained with \ours{} can transfer to a physical humanoid.}

\subsection{Datasets}
H1 needs every kind of contact, and two public datasets supply most of them.
\emph{OmniRetarget}~\citep{omniretarget} has a movable box or chair and static platforms.
We use every clip whose scene assets are released: 2{,}031 for training (1{,}826 box carrying, 100 platform climbing, 28 chair pushing, 77 chair climbing) and 73 for testing.
The test clips are all climbs, at an unseen height or with an unseen motion.
\emph{GRAIL}~\citep{grail} has static scenes and terrain.
We take sitting, slopes, curbs and stairs: 3{,}185 training clips and 795 test clips with unseen chairs and terrains.
Neither has clips in which the robot touches several movable objects, the case in which H1 expects a terrain description to fall short.
We therefore build the \emph{movable-scene task} by making the scene itself movable.
OmniRetarget fixes the platforms and step boxes of its climbing and chair clips to the ground.
We make them free rigid bodies of 1.6 to 158\,kg, while the references still keep them at rest.
The robot must therefore climb on supports that slide or tip, and its footing depends on a contact chain to the ground.
In the clips with three objects, its links touch two objects at once in 10 to 33\% of the reference frames.
We take 201 training clips with one to three movable objects (161 with two or more) and 40 test clips with an unseen platform height or motion.
One policy and one world model learn all categories of a dataset together.

\subsection{Protocol}
\label{sec:protocol}
The Unitree G1 is simulated in MuJoCo Warp~\citep{todorov2012mujoco} with self-collision, and training runs on one NVIDIA L40S GPU.
We report the success rate of the deterministic policy with averaged weights on the training and the test clips, as the mean over clips and three seeds.
The termination thresholds are 0.3\,m for the torso, wrist and ankle heights and the object position, and 0.8 for the gravity direction in the torso frame.
Two methods differ when every seed of one is above every seed of the other and the mean gap exceeds five points; otherwise they match.
We set $L{=}18$ links with 16 keypoints each, $\delta{=}15$\,cm, $M{=}8$ and $H{=}32$ (0.64\,s).
The MLP world model keeps $K{=}10$ pairs on OmniRetarget and GRAIL, and every other run uses $K{=}16$.

H1 has two tests on the input of $f_\phi$.
The \emph{no-token} test removes $\Phi$ from it.
The \emph{terrain-description} test replaces $\Phi$ with a terrain description of prior work.
The first is a \emph{height grid} of $11{\times}11$ surface heights in a 1.5\,m square around the root~\citep{grail,videomimic}.
The second is the \emph{foot and pelvis clearance} to the static scene, which approximates the terrain clearance of~\citep{tgi,xsoma}.
On the movable-scene task it also gives the clearance to each movable object.
Both are queried and differentiated at every imagined state, as $\Phi$ is.
H1 is refuted if the model of either test matches ours on every dataset, since the states alone or a terrain description then serve as well as the tokens.

H2 has two tests against model-free \emph{PPO}~\citep{schulman2017ppo}.
PPO uses the BeyondMimic recipe~\citep{beyondmimic} with the observations, rewards and terminations of our method.
We train it on all clips of a dataset and also on box carrying alone, since prior work trains one clip or one skill per policy~\citep{omniretarget,beyondmimic}.
Training efficiency is compared at \emph{equal steps}: H2 is refuted if PPO matches our success on any dataset.
\emph{Equal time} is the stricter test, because PPO simulates at least twice as fast, and we report it as well.

The policy of Section~\ref{sec:problem} reads velocities and exact poses from the simulator and cannot yet run on hardware.
H3 therefore has three tests, and the first is run here.
The \emph{student} is distilled with DAgger~\citep{dagger} and observes only proprioception, the reference, and the torso and object poses from motion capture.
It must keep 85\% of its teacher's success rate on every seed.
Falling below this threshold indicates that the policy relies on privileged simulator state.
\emph{Direct training} on this deployed observation removes the distillation stage.
If it falls below the student, distillation is still needed.
On \emph{hardware} we run ten trials per motion, as in~\citep{grail}.
H3 is refuted if the robot completes fewer than half of the trials on motions that the policy completes in simulation.

\section{Preliminary Results}
\label{sec:results}

\begin{figure}[t]
  \centering
  \includegraphics[width=\linewidth]{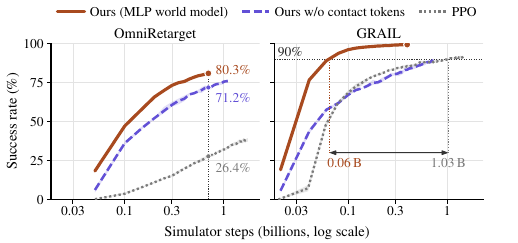}\vspace{-3mm}
  \caption{Success rate on the training clips against simulator steps (log scale) when one policy learns all clips of a dataset. Our method is trained for 0.7 billion steps on OmniRetarget and 0.39 billion on GRAIL; the model without tokens and PPO are trained longer. Labels: success rate at our step budget (left) and steps to reach 90\% (right).}
  \label{fig:curves}
\end{figure}

\begin{figure}[t]
  \centering
  \includegraphics[width=\linewidth]{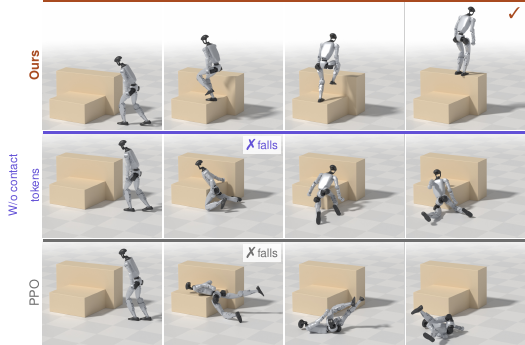}
  \caption{One platform-climbing clip executed by three policies of Table~\ref{tab:main}, left to right in time. Only ours completes the climb.}
  \label{fig:qual}
\end{figure}

\subsubsection{Unified Interface (H1)}
H1 passes both tests (Table~\ref{tab:main}).
In the no-token test, success drops on every dataset.
Platform climbing drops from 56.0\% to 3.5\% with the MLP, and from 59.8\% to 6.3\% with the Transformer (Fig.~\ref{fig:qual}).
On the movable-scene task, object poses and sizes, given to every method, do not replace the tokens.

In the terrain-description test, both baselines fall below contact tokens on OmniRetarget and on the movable-scene task.
Using the MLP world model, platform climbing reaches 18.4\% with the height grid and 38.6\% with clearance, versus 56.0\% with contact tokens.
Both baselines match contact tokens only on GRAIL, where contacts occur mainly at the feet and pelvis, which terrain features capture.

The test clips exhibit the same relative ranking on every dataset, though climbing success drops to roughly half of the training rate.

\subsubsection{Training Efficiency (H2)}
At equal simulator steps, \ours{} outperforms PPO on every dataset (Table~\ref{tab:main}, Fig.~\ref{fig:curves}).
On GRAIL, \ours{} reaches 90\% success in 0.06 billion steps compared to 1.03 billion for PPO.
Without tokens, the MLP world model only matches PPO on GRAIL and falls below it on the movable-scene task.
This gap is not merely due to multi-skill interference: even on box carrying alone, \ours{} reaches 86.2\%, whereas PPO reaches 58.4\% with five times the steps.

At equal time, \ours{} remains ahead of PPO on OmniRetarget (3.4\,h) and GRAIL (2.2\,h).
On the movable-scene task (6.3\,h), this advantage holds for the Transformer (73.7\% versus 58.7\%), while the MLP trails at 54.7\%.

\subsubsection{Sim-to-Real Transfer (H3)}
The distilled student exceeds the 85\% retention threshold on both datasets under 1 to 2\,cm and 1 to 2$^\circ$ pose localisation noise, retaining 98.3\% of its teacher's success on GRAIL training clips, 97.8\% on GRAIL test clips, and 89.7\% on OmniRetarget.

\section{Conclusion}
\label{sec:conclusion}

We introduced \ours{}, a world model that represents terrain, static scenes and movable objects through one form of input, pairwise contact tokens.
On three datasets, contact tokens gave the highest tracking success of every world-model input we tested, and terrain descriptions came close only on the static scenes of GRAIL.
At equal simulator steps, \ours{} outperformed PPO on every dataset, and a student that observes only deployable inputs kept most of its teacher's success.
With this interface, a new kind of interaction brings only its demonstrations and its geometry, while the world-model input stays fixed: where the nearest surfaces are.
Future work will extend the interface to contact chains between movable objects and evaluate the policies on a physical humanoid.

\clearpage
\bibliographystyle{plainnat}
\bibliography{references}

\end{document}